\documentclass[runningheads]{llncs}

\PassOptionsToPackage{table,dvipsnames}{xcolor}

\usepackage{accv}

\usepackage{accvabbrv}
\usepackage{graphicx}
\usepackage{booktabs}
\usepackage[permil]{overpic}
\usepackage{hyperref}
\usepackage{marvosym}
\usepackage{orcidlink}

\providecommand{\Description}[1]{}
\definecolor{best}{RGB}{255,200,200}
\definecolor{second}{RGB}{255,255,153}
\definecolor{asparagus}{rgb}{0.53,0.66,0.42}

\newcommand{\ourmethod}{Feature-Mesh\xspace}

\begin{document}

\title{\ourmethod: Semantic Mesh Reconstruction for Open-Vocabulary 3D Segmentation within One Minute}
\titlerunning{Semantic Mesh Reconstruction for Open-Vocabulary 3D Segmentation}

\author{Zhen Ling\inst{1} \and Runsong Zhu\inst{2} \and Zhixin Duan\inst{1} \and Qingzhou Mao\inst{1}\textsuperscript{\Letter}}
\authorrunning{Z.~Ling et al.}
\institute{Wuhan University, Wuhan, China \and The Chinese University of Hong Kong, Hong Kong, China}

\maketitle

\begingroup
  \renewcommand{\thefootnote}{\Letter}
  \footnotetext{Corresponding author: Qingzhou Mao, \email{qzhmao@whu.edu.cn}.}
  \endgroup

\begin{figure*}[!tbh]
\centering
\begin{overpic}[width=1.0\textwidth]{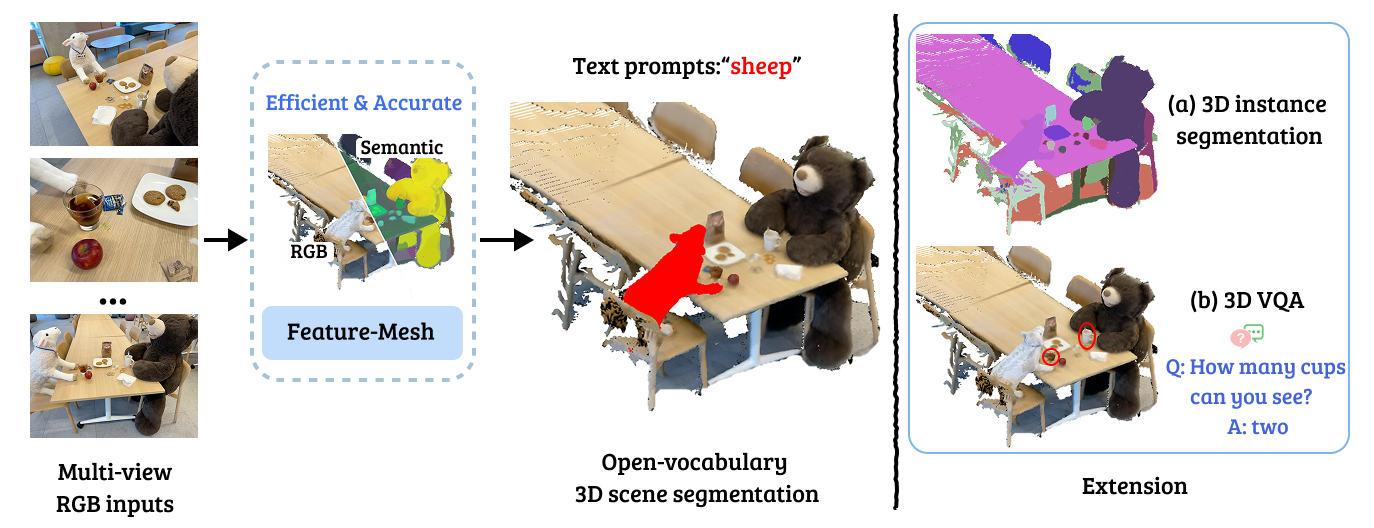}
\end{overpic}
\centering
\caption{Given multi-view RGB inputs, our \ourmethod{} efficiently reconstructs a semantic mesh that enables effective open-vocabulary 3D understanding (\eg, segmenting the \emph{sheep} from a text prompt). Beyond segmentation, \ourmethod can naturally extend to downstream tasks such as (a) 3D instance segmentation and (b) 3D visual question answering (VQA).}
\label{fig:teaser}
\end{figure*}

\begin{abstract}
Open-vocabulary 3D segmentation is an important task for many downstream applications.
However, existing methods typically rely on time-consuming optimization-based solutions, which severely limit their applicability.
In this paper, we introduce \ourmethod, an efficient solution for accurate 3D segmentation by proposing a semantic mesh representation that encodes vertex-wise language features based on basic mesh properties.
To reconstruct the semantic mesh, we first integrate 3D priors from a 3D foundation model into the classical Truncated Signed Distance Function (TSDF) framework to recover basic properties, including geometry and appearance.
Subsequently, we develop an optimization-free lifting approach for reconstructing vertex-wise language features, which consists of three key designs: principal CLIP feature compression, multi-view mesh feature fusion, and mesh-based feature smoothing.
Extensive experiments on two standard benchmarks demonstrate that our method achieves superior performance while significantly improving reconstruction efficiency by 50-290$\times$ (\ie, $\leq$ 1 minute on average).
Beyond the open-vocabulary setting, the same representation naturally extends to 3D instance segmentation and 3D visual question answering with superior performance over baselines, confirming its generality.
\end{abstract}

\section{Introduction}

Open-vocabulary 3D scene segmentation aims to predict the segments of a 3D scene corresponding to arbitrary text queries.
Without being restricted to a predefined set of semantic categories, this task supports semantically rich 3D scene understanding and serves as the cornerstone for many downstream applications, including AR/VR and robotics.

To bypass the scarcity of large-scale 3D annotation datasets~\cite{dai2017scannet}, recent works~\cite{kerr2023lerf, qin2024langsplat, wu2024opengaussian, zhu2025cos3d} explore lifting-based solutions that distill language features from 2D vision-language foundation models (\eg, CLIP~\cite{radford2021learning}, SigLIP~\cite{zhai2023sigmoid}) into 3D space.
However, this lifting process still faces two fundamental challenges. First, language features are represented in a high-dimensional space (\eg, 512-D for CLIP~\cite{radford2021learning}), imposing substantial memory and computation overhead when associated with dense 3D representations. 
Second, language features extracted independently by 2D models for each frame tend to exhibit multi-view inconsistencies, posing an additional challenge for the subsequent 3D fusion to produce spatially coherent segmentation.

Recent progress~\cite{qin2024langsplat, wu2024opengaussian, zhu2025cos3d} mainly adopts 3D Gaussian Splatting (3DGS)~\cite{kerbl20233d} as the underlying representation, embedding language features into Gaussian primitives through per-scene optimization. 
While achieving promising segmentation accuracy, these approaches share two critical limitations.
First, the Gaussian representation lacks an explicit one-to-one correspondence between 2D pixels and 3D surface points: each pixel receives blended contributions from multiple overlapping Gaussians, which inherently weakens the multi-view consistency constraint during feature lifting, limiting the final performance.
Furthermore, this optimization paradigm is computationally expensive, typically requiring tens of minutes per scene, and necessitates additional training procedures for CLIP feature compression (\eg, scene-specific autoencoders), further increasing the overall pipeline complexity and reconstruction time.

To address these limitations, we propose \ourmethod, an optimization-free framework built upon explicit mesh representations for open-vocabulary 3D semantic segmentation (see Fig.~\ref{fig:teaser}). 
Specifically, we propose a semantic mesh representation by extending a basic mesh with vertex-wise language features, which serves as the foundation of our method.
Further, we propose an optimization-free reconstruction solution for the semantic mesh.
To begin with, we leverage VGGT~\cite{wang2025vggt}, a feed-forward geometry foundation model, to instantly obtain camera poses and dense depth maps from input frames, and integrate this information through the classical TSDF framework to produce a geometric mesh with well-defined surface topology. 
Building upon this, we propose a tailored mesh-based language lifting solution that contains three key components. (i) We introduce a principal feature compression strategy that projects high-dimensional CLIP features into a compact subspace in closed form to facilitate the subsequent lifting process, while eliminating the need for time-consuming scene-specific autoencoder training.
(ii) We propose a mesh-based feature lifting scheme that exploits the explicit one-to-one projection relationship between mesh vertices and image pixels to precisely map the compressed 2D language features onto the mesh surface.
(iii) A bilateral Laplacian smoothing step is further applied on the mesh connectivity graph to enhance feature coherence across neighboring faces, yielding spatially consistent segmentation.

We evaluate the proposed framework on the standard LERF~\cite{kerr2023lerf} and 3D-OVS~\cite{liu2023weakly} benchmarks, \textit{demonstrating superior accuracy compared to existing state-of-the-art methods while running significantly faster}.
We provide detailed ablation studies to analyze the contribution of each individual module.
Furthermore, we demonstrate that our framework naturally extends to various 3D scene understanding tasks including 3D instance segmentation and 3D VQA, where it achieves state-of-the-art results, \textit{validating its strong generality beyond the open-vocabulary setting.}

Our main contributions can be summarized as follows:

\begin{itemize}

    \item We propose \ourmethod, an optimization-free open-vocabulary 3D semantic segmentation framework that leverages a compact semantic mesh representation for efficient and consistent 3D segmentation.

    \item To effectively reconstruct the 3D semantic mesh, we first integrate feed-forward geometric priors into TSDF fusion to construct a geometric mesh, and then design a tailored mesh-based language feature lifting scheme with principal feature compression and bilateral Laplacian smoothing to produce spatially coherent semantic segmentation.

    \item Extensive experiments verify that our method achieves state-of-the-art performance with a $50$-$290\times$ speedup over prior methods, and can be naturally generalized to various 3D scene understanding tasks.

\end{itemize}

\section{Related Work}
\label{sec:related_work}

\paragraph{3D Reconstruction} Neural Radiance Fields (NeRF)~\cite{mildenhall2021nerf} and its subsequent works~\cite{chen2022tensorf, liu2020neural, muller2022instant} represent scenes as implicit volumetric functions optimized through differentiable rendering, achieving photorealistic novel-view synthesis but requiring dense input views and lengthy per-scene optimization. 3D Gaussian Splatting (3DGS)~\cite{kerbl20233d, zhang2024pixel, cheng2024gaussianpro, huang20242d, yu2024mip, zhang2024gaussian} replaces the implicit volume with explicit anisotropic Gaussian primitives and a tile-based rasterizer, enabling real-time rendering while maintaining competitive visual quality. Nevertheless, 3DGS still relies on per-scene optimization from Structure-from-Motion initialization and produces an unstructured set of primitives that lacks explicit surface topology. More recently, feed-forward architectures~\cite{chen2024mvsplat, charatan2024pixelsplat, wang2024dust3r, leroy2024grounding, wang2025vggt,zhu2026eps3d} have emerged as a promising alternative that amortizes reconstruction across scenes. DUSt3R~\cite{wang2024dust3r} and MASt3R~\cite{leroy2024grounding} predict dense pointmaps from image pairs via transformer-based regression, while VGGT~\cite{wang2025vggt} further extends this paradigm to unposed multi-view inputs, jointly predicting camera parameters, dense depth, and point maps in a single forward pass without any test-time optimization.
Most feed-forward models focus on providing reliable geometric priors, and recent work such as EPS3D~\cite{zhu2026eps3d} further extends feed-forward prediction to semantic and instance features in a Gaussian representation through task-specific training.
In contrast, our method requires neither additional task-specific training nor per-scene optimization: it couples geometric priors from pretrained VGGT with optimization-free semantic feature lifting to construct an explicit mesh with vertex-wise language-aligned features for open-vocabulary querying.

\paragraph{Open-Vocabulary 3D Scene Understanding} Driven by the success of vision and vision--language models (VLMs) (\emph{e.g.}, CLIP~\cite{radford2021learning}, LSeg~\cite{li2022language}, DINO~\cite{caron2021emerging}), as well as large segmentation models (\emph{e.g.},  SAM~\cite{kirillov2023segment}, SAMv2 ~\cite{ravi2024sam}, SEEM~\cite{zou2023segment}), a rich body of work has explored embedding open-vocabulary semantics into 3D representations. NeRF-based methods~\cite{kerr2023lerf,liu2023weakly, engelmann2024opennerf} distill CLIP features into implicit radiance fields via volumetric rendering losses, yielding view-consistent semantic fields but inheriting the slow per-scene optimization and the absence of explicit surfaces from their geometric backbone. 3DGS-based methods~\cite{qin2024langsplat, shi2024language, jun2025dr, ji2025fastlgs, wu2024opengaussian, zhu2025cos3d} have become the dominant paradigm owing to their real-time rendering speed. LangSplat~\cite{qin2024langsplat} trains a scene-specific autoencoder to compress CLIP features and supervises them through splatting-based rendering. OpenGaussian~\cite{wu2024opengaussian} avoids the autoencoder by directly associating SAM-based instance features with Gaussian primitives via a two-stage training strategy. COS3D~\cite{zhu2025cos3d} further improves cross-view consistency by leveraging multi-granularity SAM masks and co-occurrence statistics. 
Despite their progress, these Gaussian-based methods face two key limitations: they lack an explicit one-to-one correspondence between each 2D pixel and its corresponding 3D surface during the lifting process, and they require time-consuming per-scene optimization.
In contrast, our method requires no time-consuming optimization and efficiently produces an explicit surface mesh that naturally provides a clearer correspondence between 2D pixels and 3D points, yielding spatially coherent and accurate open-vocabulary 3D segmentation with well-defined boundaries.
\paragraph{Lifting 2D Features to 3D}
The scarcity of large-scale 3D semantic annotations has motivated repurposing 2D foundation models~\cite{li2022language, liang2023open} as sources of 3D priors. 
A common paradigm extracts per-view semantic or language-aligned feature maps and lifts them into 3D space.
The central challenge is how to effectively fuse these per-view features into a spatially coherent 3D representation.
Rendering-based approaches~\cite{kerr2023lerf,qin2024langsplat,zhu2024pcf} supervise a 3D feature field through differentiable rendering losses, achieving tight 2D--3D alignment at the cost of per-scene training.  Direct point back-projection approaches~\cite{peng2023openscene,jatavallabhula2023conceptfusion, gu2024conceptgraphs} project features onto discrete 3D points using depth and poses, avoiding optimization but, lacking any surface-level structure prior, suffer from view-dependent noise and cross-view inconsistency. TSDF-based volumetric integration~\cite{curless1996volumetric} can naturally co-integrate per-pixel attributes alongside depth with built-in multi-view averaging; however, naively storing high-dimensional feature vectors (\emph{e.g.}, 512-D CLIP embeddings) in a dense voxel grid incurs prohibitive memory costs, limiting its practical applicability for semantic fusion. Our framework overcomes this bottleneck by compressing high-dimensional CLIP features into a compact representation via principal feature compression before efficient surface-level feature lifting, followed by a bilateral smoothing step on the extracted mesh that enforces local semantic coherence while preserving object boundaries. The resulting pipeline is training-free, operates on unposed images, and yields an explicit 3D mesh ready for open-vocabulary querying.

\begin{figure*}[!tbh]
\centering
\begin{overpic}[width=1.0\textwidth]{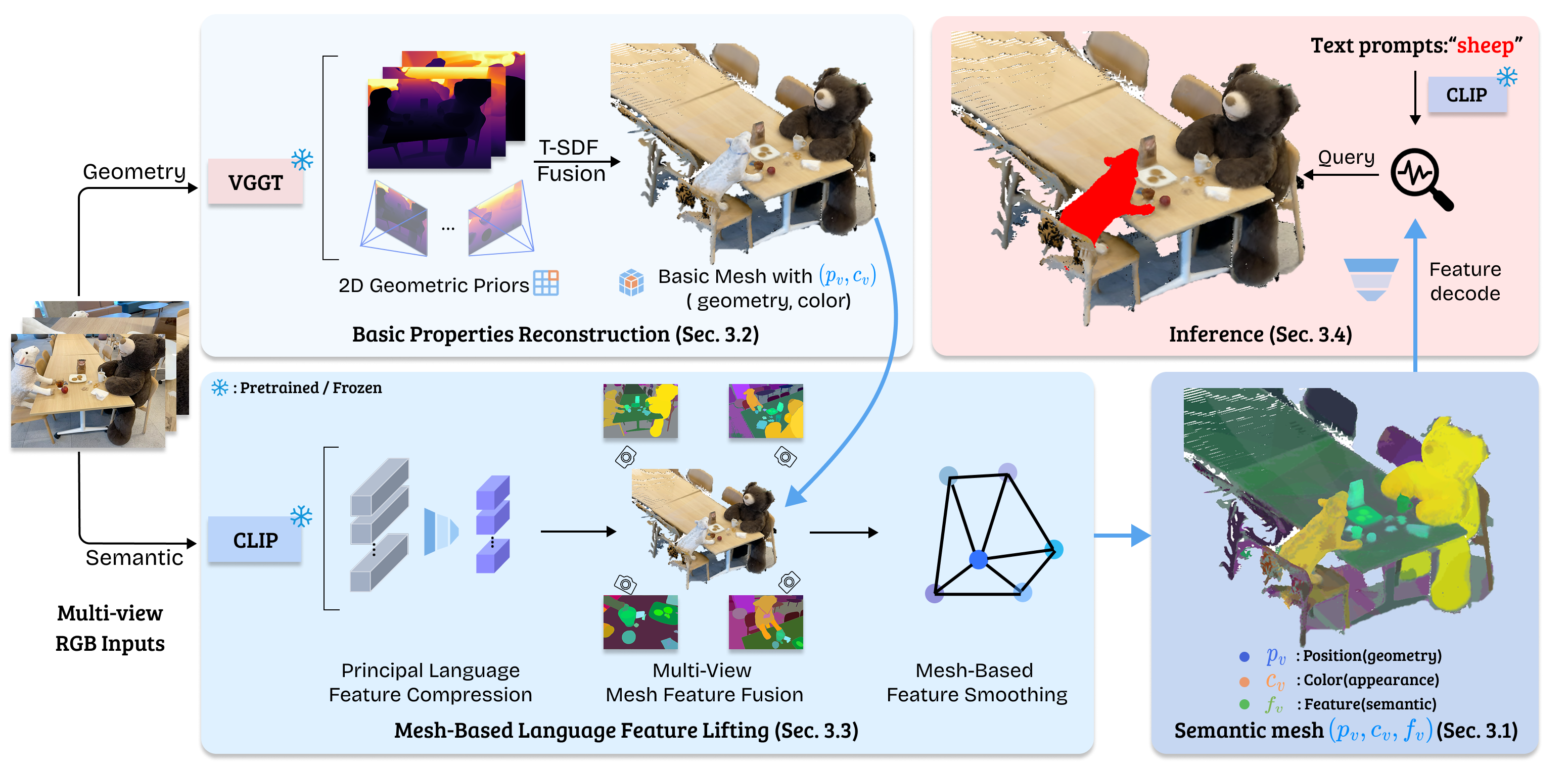}
\end{overpic}
\centering
\caption{
Overview of \ourmethod. Given multi-view RGB images, our method constructs a semantic mesh in two stages:
(1)~\textbf{Basic Properties Reconstruction} (Sec.~\ref{sec:basic_prop_reconstruction}) extracts 2D geometric priors via VGGT and integrates them through T-SDF fusion to obtain a mesh with basic 3D properties (\ie, geometry and color);
(2)~\textbf{Mesh-Based Language Feature Lifting} (Sec.~\ref{sec:langua_feat_reconstruction}) extracts high-dimensional semantic features from images using a frozen CLIP encoder, reduces their dimensionality via principal language feature compression, projects them onto mesh vertices through multi-view mesh feature fusion, and further refines them with mesh-based feature smoothing.
At \textbf{Inference} (Sec.~\ref{sec:inference}), text prompts are encoded by the same CLIP encoder and matched against the decoded per-vertex features to achieve open-vocabulary 3D segmentation.
}
\Description{
A pipeline diagram of the proposed framework. The input is a set of multi-view RGB images of an indoor scene containing a table, chairs, and a stuffed animal. The pipeline proceeds in two stages. In the upper branch, VGGT processes the input images to produce 2D geometric priors including depth and normal maps, which are then fused via T-SDF fusion into a textured 3D mesh with geometry and color. In the lower branch, a frozen CLIP encoder extracts multi-scale semantic feature maps from the input images. These features undergo principal language feature compression to reduce dimensionality, are then aggregated onto the mesh vertices through multi-view mesh feature fusion, and further refined by mesh-based feature smoothing, yielding a semantic mesh with per-vertex language features visualized in distinct colors. On the right side, the inference stage is shown: a text prompt ``sheep'' is encoded by the same CLIP encoder, and the resulting text embedding is queried against the decoded mesh features, producing a segmentation result where the target object is highlighted in red on the 3D mesh.
}
\label{fig:overview}
\end{figure*}

\section{Method}

Given a set of multi-view images $\{I_i\}_{i=1}^{N}$, our goal is to reconstruct an explicit 3D mesh in which every vertex carries a text-aligned semantic feature, enabling open-vocabulary 3D segmentation and downstream applications. Figure~\ref{fig:overview} illustrates the overview of \ourmethod. We begin by defining the semantic mesh representation (see Sec.~\ref{sec:semantic_mesh_def}), then describe the basic properties reconstruction (see Sec.~\ref{sec:basic_prop_reconstruction}).
Subsequently, we detail the tailored mesh-based language feature lifting (see Sec.~\ref{sec:langua_feat_reconstruction}). 
Finally, we present the inference protocol for open-vocabulary querying (Sec.~\ref{sec:inference}).

\subsection{Semantic Mesh Definition}
\label{sec:semantic_mesh_def}
We propose the \emph{semantic mesh} representation.
Particularly, a semantic mesh is an extended triangular mesh
$\mathcal{M}_{\mathrm{sem}}=(\mathcal{V},\mathcal{E})$
in which $\mathcal{E}$
denotes the set of connected edges and 
$\mathcal{V}$ denotes a set of vertices defined by
\begin{equation}
  \mathcal{V}
  \;=\;
  \Bigl\{\,\Bigl(
    \underbrace{\mathbf{p}_v,\;\mathbf{c}_v}_{\text{basic properties}},\;
    \underbrace{\mathbf{f}_v}_{\text{language feature}}
  \Bigr)\Bigr\}_{v=1}^{|\mathcal{V}|},
  \quad
  \mathbf{p}_v\in\mathbb{R}^{3},\;
  \mathbf{c}_v\in\mathbb{R}^{3},\;
  \mathbf{f}_v\in\mathbb{R}^{C}
\end{equation}
where $\mathbf{p}_v$ and $\mathbf{c}_v$ are the basic vertex properties (\ie, position and RGB color, respectively), and $\mathbf{f}_v$ is the corresponding semantic feature vector in the embedding space of a
vision--language model (\emph{e.g.}, CLIP~\cite{radford2021learning}) with feature dimension $C$.
Because the feature vectors are encoded in a shared vision-language space, the semantic mesh supports open-vocabulary querying: given an arbitrary text prompt, we can compute the corresponding text embedding~\cite{radford2021learning} and measure relevancy against every vertex to localize and segment objects without closed-set category constraints. 
To this end, we provide an effective and efficient solution for the semantic mesh reconstruction, and it mainly consists of two stages, \ie, the basic properties reconstruction in Sec.~\ref{sec:basic_prop_reconstruction} and language feature reconstruction in Sec.~\ref{sec:langua_feat_reconstruction}.

\subsection{Basic Properties Reconstruction}
\label{sec:basic_prop_reconstruction}
To accelerate the reconstruction process of basic properties, we adopt an efficient pipeline to first employ the 3D foundation model VGGT~\cite{wang2025vggt} for initial 3D information extraction with the TSDF fusion~\cite{curless1996volumetric, newcombe2011kinectfusion, dai2017bundlefusion, sun2021neuralrecon} process.

Technique-wise, we employ VGGT~\cite{wang2025vggt}, a Transformer-based~\cite{vaswani2017attention} feed-forward model $f_{\text{VGGT}}$ that jointly estimates camera parameters $g_i\in\mathbb{R}^{9}$ (encompassing both intrinsics and extrinsics) and per-view dense depth maps $D_i\in\mathbb{R}^{H\times W}$ in a single forward pass:
\begin{equation}
  f_{\text{VGGT}}(\{I_i\}_{i=1}^{N}) = \{g_i,\, D_i\}_{i=1}^{N}.
\end{equation}
Subsequently, we can calculate the basic properties by fusing the depth maps with corresponding poses in TSDF. Concretely, we discretize 3D space into a regular voxel grid.
For each voxel $\mathbf{x}$, it contains the signed distance function value $\mathcal{D}(\mathbf{x})$ and weight $W(\mathbf{x})$, both initialized to zero.
For each incoming depth map, the center point of every voxel $\mathbf{x}$ is
projected into camera $i$ to obtain pixel coordinates $\mathbf{u}$.
Then, the signed distance observation $sdf_i(\mathbf{x})$ for voxel $x$ in camera $i$ is computed as the difference between the observed
depth $D_i(\mathbf{u})$ and the distance from $\mathbf{x}$ to the
camera center $\mathbf{C}_i$:
\begin{equation}
  sdf_i(\mathbf{x})
  \;=\;
  D_i(\mathbf{u}) \;-\; \lVert\mathbf{x} - \mathbf{C}_i\rVert
\end{equation}
and clamped to a truncation band $[-\mu,\,\mu]$,
yielding the truncated observation
$\mathit{tsdf}_i(\mathbf{x}) = \mathrm{clamp}\bigl(sdf_i(\mathbf{x}),\,-\mu,\,\mu\bigr)$.
To integrate the $i$-th frame, we progressively update the $\mathcal{D}(\mathbf{x})$ and $W(\mathbf{x})$ as:
\begin{equation}
  \mathcal{D}(\mathbf{x})
  = \frac{W(\mathbf{x})\,\mathcal{D}(\mathbf{x})
          \;+\; w_i(\mathbf{x})\,\mathit{tsdf}_i(\mathbf{x})}
         {W(\mathbf{x}) \;+\; w_i(\mathbf{x})},
  \quad
  W(\mathbf{x})
  = W(\mathbf{x}) + w_i(\mathbf{x})
\end{equation}
where $w_i(\mathbf{x})$ is a confidence weight in camera $i$ and we set 1 by default.
After all views have been integrated, we extract the zero-crossing
isosurface as an explicit triangular mesh using Marching
Cubes~\cite{lorensen1998marching}, yielding per-vertex positions $\mathbf{p}_v$ and corresponding colors $\mathbf{c}_v$, representing the basic appearance and geometry information for the 3D scene.

\subsection{Mesh-Based Language Feature Lifting}
\label{sec:langua_feat_reconstruction}
Based on the reconstructed basic 3D mesh, we aim to faithfully reconstruct the language feature in 3D, completing the semantic mesh recovery. 
Naturally, we can distill the 2D foundation model (\ie, CLIP~\cite{radford2021learning}) from multi-view images to a mesh.
However, due to inherently high-dimensional properties for such language features, a naive distillation easily introduces the memory issue. 
To this end, we develop an effective and efficient distillation solution, which includes three key designs: principal language feature compression, multi-view mesh feature fusion, and mesh-based feature smoothing.

\subsubsection{Principal Language Feature Compression}
\label{sec:clip_compression}
Here, we employ the CLIP model to extract powerful open-vocabulary visual features, resulting in a high-dimensional 2D language feature map.
To enable a memory-efficient solution, we propose a principal feature compression process.
Concretely, we first collect the set of all region-level CLIP features ${\mathbf{f}(\mathbf{u})}$ across every frame.
Then, we leverage the classic principal component analysis (PCA) algorithm to project high-dimensional CLIP features into low-dimensional features that preserve the principal semantic variance while reducing memory consumption by an order of magnitude.
Note that, the whole process is highly efficient and the produced projection matrix $\mathbf{P}\in\mathbb{R}^{C\times d}$ is retained for decoding full-dimensional features at inference time (Sec.~\ref{sec:inference}).

\subsubsection{Multi-View Mesh Feature Fusion.}
\label{sec:feature_fusion}
Given the triangular mesh $\mathcal{M}=(\mathcal{V},\mathcal{E})$ reconstructed in Sec.~\ref{sec:basic_prop_reconstruction}, we further assign per-vertex language features by projecting mesh vertices into the compressed feature maps obtained above.
Since the mesh already provides a compact surface representation, low-dimensional feature fusion can be performed efficiently directly on its vertices.
Concretely, for each 3D vertex $v\in\mathcal{V}$, we project it into the $i$-th camera using the estimated extrinsic and intrinsic parameters to obtain the pixel coordinate $\mathbf{u}_i$.
A visibility check is performed to discard projections that fall outside the image boundary or correspond to points behind the camera plane, or lie beyond the truncation distance from the observed surface.
For each visible projection, we retrieve the compressed CLIP feature $\mathbf{f}_i(\mathbf{u})\in\mathbb{R}^{d}$ from the $i$-th feature map via bilinear interpolation.

The per-vertex semantic feature $\mathbf{f}_v$ is then obtained by progressively fusing observations across all $N$ views through a weighted running average.
Mathematically, the update in the $i$-th frame can be formulated as
\begin{equation}
  \mathbf{f}_v
  = \frac{W(v)\,\mathbf{f}_v
          \;+\; w_i(v)\,\mathbf{f}_i(\mathbf{u})}
         {W(v) \;+\; w_i(v)},
  \quad
  W(v) = W(v) + w_i(v)
\end{equation}
where $\mathbf{f}_v$ and $W(v)$ are the accumulated feature and weight at vertex $v$ (both initialized to zero), and $w_i(v)$ is the per-frame confidence weight, set to $1$ for visible projections and $0$ otherwise.

\subsubsection{Mesh-Based Feature Smoothing}
\label{sec:mesh_smooth}

Although the multi-view mesh feature fusion aggregates information across views, the resulting per-vertex features may still contain local noise, which can introduce artifacts.
Hence, we further propose a mesh-based feature smoothing to impose the 3D structure prior.
In particular, we adopt a \emph{bilateral Laplacian smoothing} scheme~\cite{tomasi1998bilateral, fleishman2003bilateral} that leverages both mesh topology and feature-space affinity. Let $\mathcal{N}(v)$ denote the set of vertices that share a mesh edge with $v$. Each feature $\mathbf{f}_v$ is updated as:
\begin{equation}
  \mathbf{f}_v
  \;=\;
  (1-\lambda)\,\mathbf{f}_v
  \;+\;
  \lambda\,
  \frac{\sum_{q\in\mathcal{N}(v)}
        w_{vq}\,\mathbf{f}_q}
       {\sum_{q\in\mathcal{N}(v)} w_{vq}}
\end{equation}
where $\lambda\in(0,1)$ balances the original feature against neighborhood agreement. The bilateral weight
\begin{equation}
  w_{vq}
  \;=\;
  \exp\!\Bigl(-\frac{\lVert\mathbf{f}_v
                      -\mathbf{f}_q\rVert^{2}}
                     {2\sigma^{2}}\Bigr)
\end{equation}
measures feature-space similarity between vertex $v$ and its neighbor
$q$: semantically similar neighbors contribute substantially, while
those across a semantic boundary are effectively suppressed. The
bandwidth $\sigma$ is set to the median pairwise feature distance over
all mesh edges, adapting automatically to each scene. Vertices carrying
no valid semantic observation are excluded from both aggregation and update. 
The update is applied for $K$ iterations, after which the mesh is ready for open-vocabulary querying.

\subsection{Inference}
\label{sec:inference}

Once the semantic mesh is obtained, it can support 3D semantic segmentation from any given text queries.
Specifically, we apply an inverse principal feature compression transformation—using the projection matrix $\mathbf{P}$ saved during compression (Sec.~\ref{sec:clip_compression})—to reconstruct each per-vertex feature $\mathbf{f}_v$ from $\mathbb{R}^{d}$ back to $\mathbb{R}^{C}$, recovering full-dimensional CLIP features for open-vocabulary querying.
Following the common practice~\cite{kerr2023lerf, qin2024langsplat}, the relevancy score between a decoded 3D feature $\mathbf{f}_v$ and the query is formulated as 
\begin{equation}
  S(v) = \min_j \frac{\exp(\mathbf{f}_v\cdot \mathbf{f}_{\text{text}})}{\exp(\mathbf{f}_v \cdot \mathbf{f}_{\text{text}}) + \exp(\mathbf{f}_v \cdot \mathbf{f}_{\text{canon}}^j)},
\end{equation}
where $\{\mathbf{f}_{\text{canon}}^j\}$ are CLIP embeddings of a set of predefined canonical phrases (\ie, ``object'', ``things'', ``stuff'', ``texture'').
The final 3D mesh segmentation mask $M$ is obtained by retaining only those vertices whose scores exceed a predefined threshold $\tau$ by $M = \mathbf{1}\!\bigl[\,S(v) \geq \tau\,\bigr]$, where $S(v)$ is the relevancy score of vertex $v$, and $\mathbf{1}[\cdot]$ is the indicator function.

\section{Experiments}

\subsection{Settings}

\paragraph{Implementation details.}
All input images are processed using VGGT~\cite{wang2025vggt} to jointly
estimate depth maps and camera parameters.
For fast 2D semantic feature extraction, we employ MobileSAMv2~\cite{zhang2023mobilesamv2} to generate class-agnostic masks and MaskCLIP (ViT-B/16)~\cite{zhou2022extract} to extract 512-D region-level CLIP embeddings, which are subsequently
compressed to 48-D via principal feature compression.
For TSDF fusion, the voxel grid resolution is set to $512^3$ and the truncation distance is $5\times$ the voxel size.
All experiments are conducted on a single NVIDIA RTX 4090 GPU.
More details are provided in the supplementary material.

\paragraph{Datasets.}
We evaluate our method on two datasets (\ie, LERF dataset and 3D-OVS dataset) for open-vocabulary 3D scene understanding. 
Both the LERF dataset and 3D-OVS dataset provide per-frame semantic masks along with per-scene category lists for open-vocabulary 3D segmentation evaluation.
For fair comparisons, we select 20 RGB images for each scene as input in our method and baselines, and use 4 to 7 annotated images for novel-view evaluation.
To ensure a fair evaluation protocol, we use the same query set for comparison.

\paragraph{Baselines.}
We compare our method with three representative open-vocabulary
3D segmentation approaches: LangSplat~\cite{qin2024langsplat},
OpenGaussian~\cite{wu2024opengaussian}, and COS3D~\cite{zhu2025cos3d}.
For fairness, all baselines are evaluated under the same camera poses and images.

\paragraph{Metrics.}
We evaluate all methods using mean Intersection over Union (mIoU)
and mean Accuracy (mAcc) for segmentation quality on both the LERF and 3D-OVS datasets. We also report the per-scene processing time to assess efficiency.

\subsection{Main Results}

\begin{figure*}[!tbh]
\centering

\begin{overpic}[width=1.0\textwidth]
{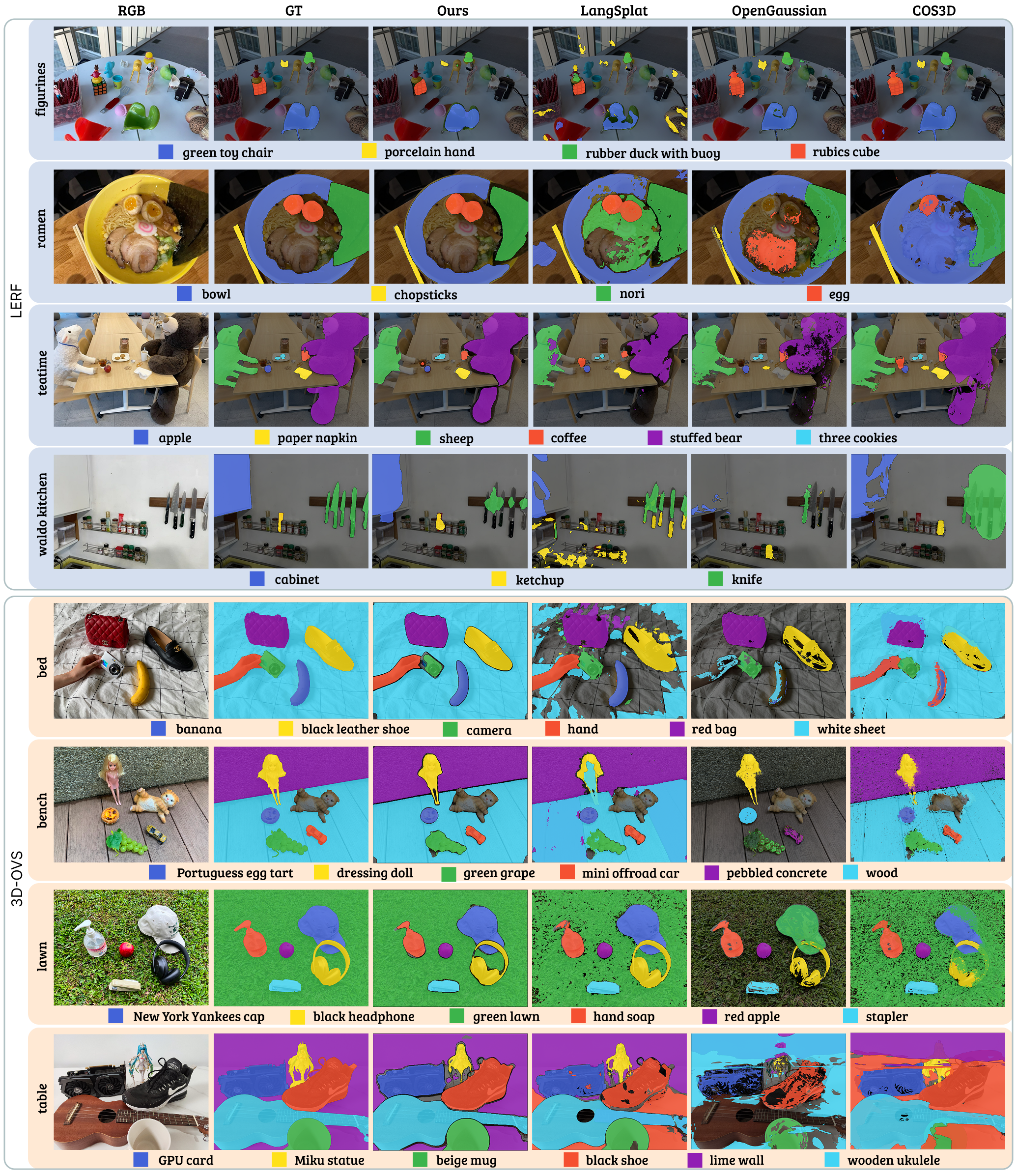}
\end{overpic}
\centering
\caption{Qualitative comparisons of open-vocabulary 3D segmentation on the LERF dataset (top) and the 3D-OVS dataset (bottom).}
\Description{A grid of qualitative segmentation results organized into eight rows grouped by two datasets. The top four rows, enclosed in a blue border and labeled LERF, show scenes named figurines, ramen, teatime, and waldo-kitchen. The bottom four rows, enclosed in an orange border and labeled 3D-OVS, show scenes named bed, bench, lawn, and table. Each row contains six images arranged in columns labeled RGB, GT, Ours, LangSplat, OpenGaussian, and COS3D. The RGB column displays a color photograph of the scene; the GT column shows ground-truth segmentation masks with distinct colors per object category; the remaining four columns show predicted segmentation masks from each method. Color-coded legends below each row list the queried object categories. In most scenes, the Ours column produces masks whose shapes and colors closely match the GT column, with smooth boundaries around objects. The LangSplat and OpenGaussian columns frequently show fragmented patches and spatially diffused regions, particularly visible in the ramen and waldo-kitchen rows. The COS3D column often exhibits boundary leakage where mask colors extend into adjacent objects, especially noticeable in the bed and lawn rows.}
\label{fig:2D_masks}
\end{figure*}

\paragraph{Quantitative Comparisons.}
Tables~\ref{tab:lerf_results} and~\ref{tab:3dovs_results} report segmentation quality and per-scene processing time on the LERF and 3D-OVS benchmarks, respectively.
On LERF, \ourmethod{} ranks first with 54.41\% mIoU and 91.19\% mAcc, surpassing the previous best COS3D~\cite{zhu2025cos3d} by 0.77 and 14.74 points, respectively. The large mAcc margin reflects markedly more balanced per-query recognition, and the gains are clearest on the cluttered waldo-kitchen, where our mAcc (75.00\%) nearly doubles that of COS3D and LangSplat~\cite{qin2024langsplat}. On 3D-OVS the advantage is larger: we reach 87.42\% mIoU and a perfect 100\% mAcc, exceeding LangSplat by 10.30 and COS3D by 11.67 points in mIoU while missing no target category.
Crucially, our~\ourmethod{} reconstructs a scene in about 0.80 min on LERF and 0.54 min on 3D-OVS, roughly $50$ to $290\times$ faster than the per-scene optimization baselines OpenGaussian~\cite{wu2024opengaussian} and LangSplat. Attaining the best accuracy at a small fraction of their cost validates the effectiveness of our semantic mesh representation for open-vocabulary 3D understanding.

\paragraph{Qualitative Comparisons.}
As shown in Figure~\ref{fig:2D_masks}, LangSplat and OpenGaussian often split single objects into fragmented patches (\eg, the \emph{chopsticks} in ramen), while COS3D leaks across object boundaries, most visibly on bed and lawn. In contrast, \ourmethod{} produces spatially coherent masks with well-delineated contours. These observations, along with the quantitative gains, confirm that our semantic mesh representation yields cleaner, more complete segmentation.

\begin{table*}[t]
  \centering
  \caption{Quantitative comparisons on the LERF dataset. We report mIoU (\%), mAcc (\%), and processing time (min) for each scene.}
  \label{tab:lerf_results}
  \resizebox{\textwidth}{!}{%
  \begin{tabular}{l | ccc | ccc | ccc | ccc | ccc}
    \toprule
    & \multicolumn{3}{c|}{\textbf{mean}}
    & \multicolumn{3}{c|}{\textit{figurines}}
    & \multicolumn{3}{c|}{\textit{ramen}}
    & \multicolumn{3}{c|}{\textit{teatime}}
    & \multicolumn{3}{c}{\textit{waldo-kitchen}} \\
    \textbf{Method}
    & \textbf{mIoU} & \textbf{mAcc} & \textbf{time}
    & mIoU & mAcc & time
    & mIoU & mAcc & time
    & mIoU & mAcc & time
    & mIoU & mAcc & time \\
    \midrule
    OpenGaussian~\cite{wu2024opengaussian}
    & 45.79 & 64.60 & 42.52
    & 62.55 & 88.89 & 42.25
    & 46.53 & 63.64 & 29.69
    & 57.41 & 80.85 & 46.93
    & 16.65 & 25.00 & 51.22 \\
    COS3D~\cite{zhu2025cos3d}
    & 53.64 & 76.45 & 47.59
    & \cellcolor{best}\textbf{71.49} & 88.89 & 46.66
    & 44.97 & 79.55 & 38.53
    & 65.78 & 93.62 & 48.52
    & 32.32 & 43.75 & 56.65 \\
    LangSplat~\cite{qin2024langsplat}
    & 45.34 & 70.22 & 66.83
    & 44.25 & 59.26 & 65.97 
    & \cellcolor{best}\textbf{56.09} & 86.36 & 55.07
    & 61.42 & 91.49 & 66.65
    & 19.61 & 43.75 & 79.65 \\
    \midrule
    \textbf{Ours}
    & \cellcolor{best}\textbf{54.41} & \cellcolor{best}\textbf{91.19} & \cellcolor{best}\textbf{0.80}
    & {55.22} & \cellcolor{best}\textbf{96.30} & \cellcolor{best}\textbf{1.13}
    & 52.91 & \cellcolor{best}\textbf{97.73} & \cellcolor{best}\textbf{0.57}
    & \cellcolor{best}\textbf{66.37} & \cellcolor{best}\textbf{95.74} & \cellcolor{best}\textbf{0.87}
    & \cellcolor{best}\textbf{43.13} & \cellcolor{best}\textbf{75.00} & \cellcolor{best}\textbf{0.65} \\
    \bottomrule
  \end{tabular}%
  }
  
\end{table*}

\begin{table*}[t]
  \centering
  \caption{Quantitative comparisons on the 3D-OVS dataset. We report mIoU (\%), mAcc (\%), and processing time (min) for each scene.}
  \label{tab:3dovs_results}
  \resizebox{\textwidth}{!}{%
  \begin{tabular}{l | ccc | ccc | ccc | ccc | ccc}
    \toprule
    & \multicolumn{3}{c|}{\textbf{mean}}
    & \multicolumn{3}{c|}{\textit{bed}}
    & \multicolumn{3}{c|}{\textit{bench}}
    & \multicolumn{3}{c|}{\textit{lawn}}
    & \multicolumn{3}{c}{\textit{table}} \\
    \textbf{Method}
    & \textbf{mIoU} & \textbf{mAcc} & \textbf{time}
    & mIoU & mAcc & time
    & mIoU & mAcc & time
    & mIoU & mAcc & time
    & mIoU & mAcc & time \\
    \midrule
    OpenGaussian~\cite{wu2024opengaussian}
    & 52.35 & 78.69 & 57.72
    & 59.06 & 83.33 & 65.23
    & 50.49 & 71.43 & 61.20
    & 56.62 & 83.33 & 57.32
    & 43.23 & 76.67 & 47.13 \\
    COS3D~\cite{zhu2025cos3d}
    & 75.75 & 96.67 & 59.72
    & 73.52 & 100.00 & 56.86
    & \cellcolor{best}\textbf{89.26} & 100.00 & 64.68
    & 78.24 & 100.00 & 62.64
    & 61.96 & 86.67 & 54.71 \\
    LangSplat~\cite{qin2024langsplat}
    & 77.12 & 94.17 & 155.51
    & 70.41 & 90.00 & 102.38
    & 85.88 & 100.00 & 201.64
    & 83.79 & 100.00 & 199.07
    & 68.39 & 86.67 & 118.95 \\
    \midrule
    \textbf{Ours}
    & \cellcolor{best}\textbf{87.42} & \cellcolor{best}\textbf{100} & \cellcolor{best}\textbf{0.54}
    & \cellcolor{best}\textbf{88.11} & \cellcolor{best}\textbf{100.00} & \cellcolor{best}\textbf{0.55}
    &{88.77} & \cellcolor{best}\textbf{100.00} & \cellcolor{best}\textbf{0.52}
    & \cellcolor{best}\textbf{85.77} & \cellcolor{best}\textbf{100.00} & \cellcolor{best}\textbf{0.53}
    & \cellcolor{best}\textbf{87.04} & \cellcolor{best}\textbf{100.00} & \cellcolor{best}\textbf{0.56} \\
    \bottomrule
  \end{tabular}%
  }
\end{table*}

\subsection{More Analysis}
\label{sec:ablation}

We conduct ablation studies on the LERF dataset to validate four key design choices: the 3D representation, the smoothing strategy, the feature compression, and the sensitivity to the principal feature compression target dimensionality. We then report per-component reconstruction time for efficiency analysis.

\subsubsection{Effect of 3D Representation.}
We compare point cloud, Gaussian(implemented following AnySplat~\cite{jiang2025anysplat}), and mesh representations using the same VGGT backbone, feature compression, and lifting mechanism. As shown in Table~\ref{tab:representation}, the mesh achieves the highest mIoU, suggesting that its explicit surface structure benefits feature
lifting. 
\subsubsection{Effect of Smoothing Strategy}

Without smoothing, per-vertex features fused from multiple views retain local noise and produce fragmented masks, yielding 50.40\% mIoU (Table~\ref{tab:ablation}). Our bilateral Laplacian smoothing weights each neighbor by a Gaussian kernel on feature-space distance, averaging within homogeneous regions while suppressing diffusion across object boundaries. This raises mIoU by 4.01 points to 54.41\% at negligible cost, verifying its effectiveness.

\subsubsection{Effect of Feature Compression Strategy}

Without compression, fusing 512-D CLIP features exceeds GPU memory in our implementation (Table~\ref{tab:ablation}). The autoencoder requires per-scene training and achieves 36.90\% and 43.39\% mIoU at dimensions 3 and 48, respectively.
In contrast, principal feature compression is a closed-form step that avoids such training and achieves 54.41\% mIoU at 48 dimensions. Compared with the 48-D autoencoder, it improves mIoU by 11.02 points while reducing total reconstruction time from 3.12 to 0.80 min, demonstrating both higher accuracy and greater efficiency.

\subsubsection{Sensitivity to Principal Feature Compression Target Dimension}

\begin{figure}[t]
  \centering
  \begin{minipage}[c]{0.60\linewidth}
    \centering
    
    \captionof{table}{Effect of 3D representation on LERF.}
    \label{tab:representation}
    \resizebox{\linewidth}{!}{%
    \begin{tabular}{lccc}
    \toprule
    Representation & Point cloud & Gaussian & Mesh (Ours) \\
    \midrule
    mIoU (\%)$\uparrow$ & 35.45 & 43.92 & \textbf{54.41} \\
    \bottomrule
    \end{tabular}%
    }
    
    \captionof{table}{Ablation study on key design choices evaluated on the LERF
    dataset. Each group modifies one component while keeping the rest at our
    default setting. Time denotes the total reconstruction time.}
    \label{tab:ablation}
    \resizebox{\linewidth}{!}{%
    \begin{tabular}{l | c c}
      \toprule
      Setting & mIoU(\%)$\uparrow$ & Time(min)$\downarrow$ \\
      \midrule
      \multicolumn{3}{l}{\textit{Feature Smoothing}} \\
      w/o smoothing                & 50.40 & 0.6 \\
      w/ Bilateral Laplacian (Ours)& 54.41 & 0.8 \\
      \midrule
      \multicolumn{3}{l}{\textit{Feature Compression Strategy}} \\
      Direct CLIP (no compression) & OOM & OOM \\
      Autoencoder (default dim 3 in baseline~\cite{qin2024langsplat})      & 36.90 & 2.87 \\
      Autoencoder (same dim 48 as our method)      & 43.39 & 3.12 \\
      principal feature compression (Ours)                   & 54.41 & 0.8 \\
      \bottomrule
    \end{tabular}%
    }

  \end{minipage}
  \hfill
  \begin{minipage}[c]{0.38\linewidth}
    \centering
    \includegraphics[width=\linewidth]{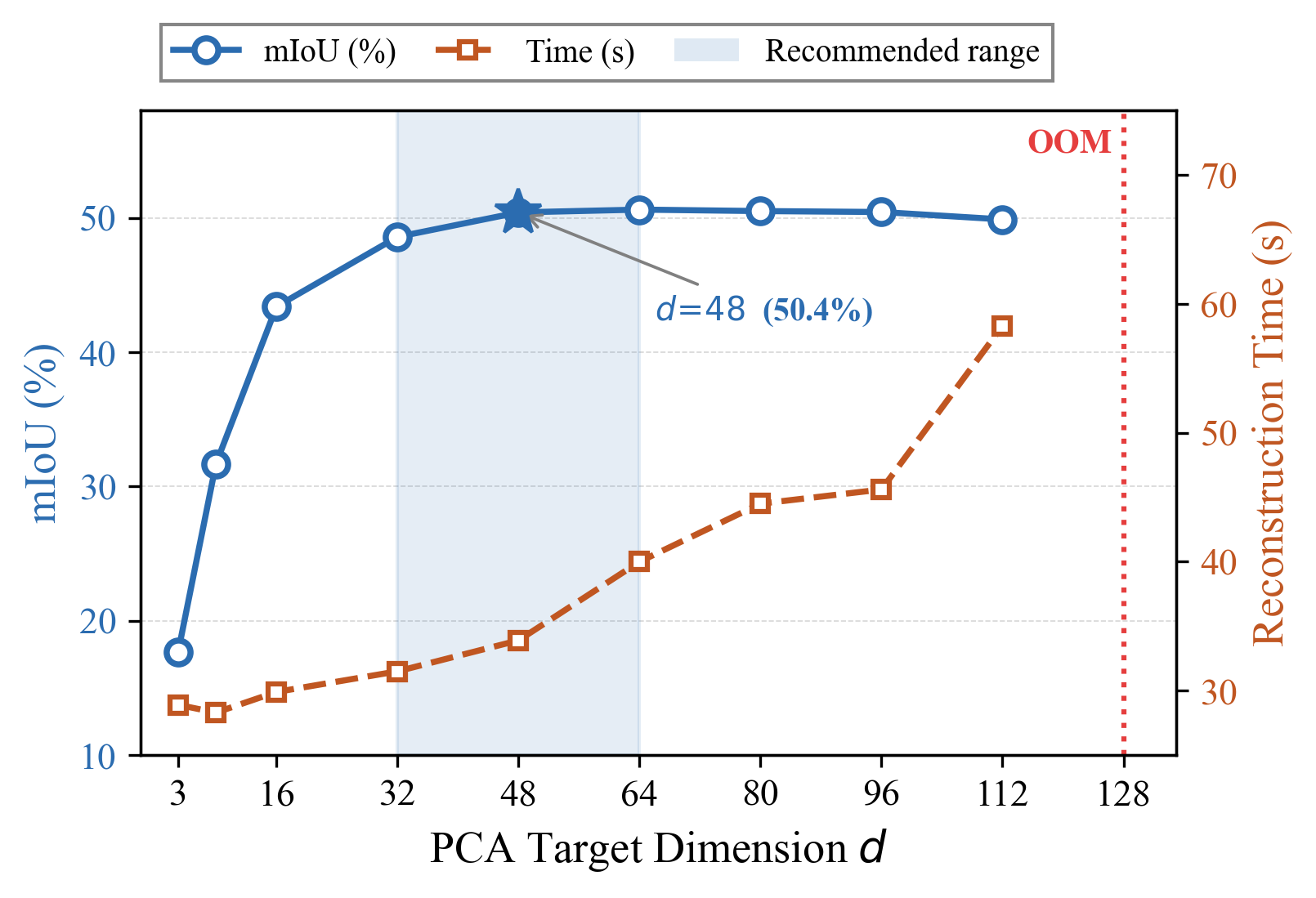}
    \caption{Trade-off between accuracy and reconstruction time as a function of the principal feature compression target dimension $d$,  evaluated without smoothing. We select $d{=}48$ for all experiments to balance accuracy and efficiency.}
    \Description{A dual-axis line chart showing the trade-off between segmentation accuracy and reconstruction time as the PCA target dimension d varies. The horizontal axis lists PCA target dimensions: 3, 8, 16, 32, 48, 64, 80, 96, 112, and 128. The left vertical axis shows mIoU in percent ranging from 10 to above 50, and the right vertical axis shows reconstruction time in seconds. A solid blue line with circle markers represents mIoU: it rises steeply from approximately 18\% at d=3 to about 48\% at d=32, reaches a peak of 50.4\% at d=48 marked by a filled star, remains nearly flat through d=64, 80, and 96 at roughly 50--51\%, and slightly drops to about 50\% at d=112. A dashed orange line with square markers represents reconstruction time: it increases slowly from around 38 seconds at d=3 to about 43 seconds at d=48, then rises more steeply to approximately 52 seconds at d=96 and jumps sharply to about 70 seconds at d=112. At d=128, a vertical red dotted line is drawn with the label ``OOM'', indicating an out-of-memory error. A light blue shaded band highlights the recommended range between d=32 and d=64. An annotation arrow points to the star marker at d=48, labeling it ``d=48 (50.4\%)''.}
    \label{fig:pca_dim}
  \end{minipage}
\end{figure}

To justify the default $d{=}48$, we sweep $d \in \{3, \dots, 128\}$ over ten values (Figure~\ref{fig:pca_dim}). mIoU rises steeply for $d \le 16$, then saturates near its peak across $32 \le d \le 96$, slightly declines at $d{=}112$, and runs out of memory at $d{=}128$. Reconstruction time grows increasingly fast with $d$. Beyond $d{\approx}48$, the added components seem to mostly encode intra-class variability rather than discriminative information, so accuracy stops improving while cost keeps rising. We therefore adopt $d{=}48$, which achieves near-peak accuracy while balancing efficiency and memory usage.

\subsubsection{Runtime Breakdown}

We further break down the computational cost of the pipeline. Table~\ref{tab:runtime_breakdown} reports the average per-stage runtime on LERF, grouped into geometry reconstruction and feature lifting.
The full pipeline runs in 47.983\,s per scene on average, well under one minute. Geometry reconstruction takes only 7.5\,s, and the optimization-free semantic lifting accounts for the rest, cutting the minutes-long per-scene optimization of prior methods~\cite{ye2024gaussian,zhu2025cos3d} down to seconds.
\begin{table}[t]
  \centering
  \caption{Average runtime breakdown on LERF, reported in seconds.
  }
  \label{tab:runtime_breakdown}
  \setlength{\tabcolsep}{12pt}
  \begin{tabular}{l | c c | c}
    \toprule
    Stage & Geometry Rec. & Feature Lifting & Total \\
    \midrule
    Time & 7.504 & 40.479 & 47.983 \\
    \bottomrule
  \end{tabular}
\end{table}

\subsection{Extension Experiment}

To further examine the generality of our feature mesh formulation beyond the open-vocabulary setting, we conduct two extension experiments: 3D instance segmentation and 3D visual question answering (VQA). These tasks instantiate the same mesh-based lifting principle with different 2D foundation-model features.

\subsubsection{3D Instance Segmentation}

Beyond language-aligned semantic features,
our framework can also leverage 2D discrete instance information to provide 3D instance segmentation.
Specifically, we employ SAM~\cite{kirillov2023segment} to extract 2D instance masks and use DEVA~\cite{cheng2023tracking} to associate consistent instance IDs across views.
The resulting masks are converted into one-hot vectors and fused onto the mesh.
We compare against two Gaussian-based state-of-the-art baselines, Gaussian Grouping~\cite{ye2024gaussian} and Unified-Lift~\cite{zhu2025rethinking}, adopting the evaluation metrics introduced in Gaussian Grouping~\cite{ye2024gaussian}.
As shown in Table~\ref{tab:instance}, \ourmethod{} reaches 69.41\% mIoU and 60.43\% mBIoU, surpassing the best baseline Gaussian Grouping by 9.13 and 6.90 points while running in only 0.9 min per scene (about $22\times$ faster). This shows that our mesh-based lifting extends naturally from semantic-level understanding to instance-level understanding, gaining both accuracy and speed. Visual results are provided in Supp.

\begin{table}[t]
  \centering
  \caption{Extension to instance segmentation on the LERF dataset. We report the overall average mIoU (\%), mBIoU (\%) following Gaussian Grouping~\cite{ye2024gaussian}, and processing time (min) for efficiency comparisons.}
  \label{tab:instance}
  \setlength{\tabcolsep}{12pt}
  \begin{tabular}{l | c c c}
    \toprule
    Method & mIoU(\%) & mBIoU(\%) & Time(min)\\
    \midrule
    Gaussian Grouping~\cite{ye2024gaussian}  & 60.28 & 53.53 & 19.8 \\
    Unified-Lift~\cite{zhu2025rethinking} & 57.57 & 49.98 & 41.5 \\
    Ours & \cellcolor{best}\textbf{69.41} & \cellcolor{best}\textbf{60.43} & \cellcolor{best}\textbf{0.9} \\
    \bottomrule
  \end{tabular}
\end{table}

\subsubsection{3D Visual Question Answering (VQA)}
Moreover, \ourmethod{} can further support 3D VQA by lifting the LLM-aligned vision tokens of a 2D MLLM (\eg, LLaVA-OV) with the same pipeline. 
Following the protocol of SplatTalk~\cite{thai2025splattalk}, we evaluate on ScanQA~\cite{azuma2022scanqa} and compare against 2D image and video MLLMs (\eg, GPT-4V~\cite{openai2023gpt4v}, Claude~\cite{anthropic2024claude3}, and LLaVA-OV~\cite{li2024llava-ov}) as well as the 3D-grounded SplatTalk.
As shown in Table~\ref{tab:vqa}, \ourmethod{} outperforms all baselines on every metric, improving CIDEr from 61.7 (SplatTalk) to 69.1. This indicates that the lifted feature mesh provides effective 3D-grounded visual tokens for reasoning-based scene understanding, extending our framework beyond the segmentation task.
Visual results are provided in Supp.

\begin{table}[t]
   \centering
   \caption{Extension to 3D visual question answering on ScanQA~\cite{azuma2022scanqa}. We adopt the same metrics used in SplatTalk~\cite{thai2025splattalk} for comparisons.}
   \label{tab:vqa}
   \begin{tabular}{l | c c c c c}
     \toprule
     Method & CIDEr & ROUGE & EM@1 & EM@1-R & METEOR\\
     \midrule
     VideoChat2~\cite{li2024mvbench}  & 49.2 & 28.2 & 19.2 & - & 9.5 \\
     GPT-4V~\cite{openai2023gpt4v}  & 59.6 & 33.4 & - & - & 13.5 \\
     Claude~\cite{anthropic2024claude3}  & 57.7 & 29.3 & - & - & 10.0 \\
     LLaVA-NeXT-Video~\cite{li2024llava}  & 46.2 & 27.8 & - & - & 9.1 \\
     LLaVA-OV~\cite{li2024llava-ov}  & 50.0 & 29.4 & 15.6 & 32.5 & 13.0 \\
     SplatTalk~\cite{thai2025splattalk}  & 61.7 & 32.7 & 17.1 & 32.2 & 14.2 \\
     \midrule
     Ours & \cellcolor{best}\textbf{69.1} & \cellcolor{best}\textbf{36.0} & \cellcolor{best}\textbf{22.0} &
     \cellcolor{best}\textbf{37.6} & \cellcolor{best}\textbf{14.5} \\
     \bottomrule
   \end{tabular}
\end{table}

\section{Conclusion}

This paper introduces \ourmethod, an efficient solution for high-quality open-vocabulary 3D segmentation based on the semantic mesh representation.
To enable fast reconstruction, we first reconstruct the basic mesh by leveraging the geometric prior in a 3D reconstruction model.
Particularly, we subsequently introduce a tailored optimization-free mesh-based language feature lifting algorithm.
Experiments on the LERF and 3D-OVS benchmarks show that our method not only achieves superior accuracy while reducing processing time by up to two orders of magnitude, but also supports further extensions to 3D instance segmentation and visual question answering.

\noindent\textbf{Limitations and Future Work.}\quad
Our method focuses on static 3D scene understanding, where it provides an efficient and accurate representation that serves as a solid foundation for further extension.
We highlight two promising directions.
First, the current pipeline reconstructs a scene from a fixed set of views in a single batch; extending it to an \emph{online} setting, where the semantic mesh is incrementally built and updated as new frames arrive, would enable interactive, on-the-fly 3D understanding for robotics and AR/VR.
Second, our formulation assumes a static scene; incorporating temporal cues to model \emph{dynamic} objects and moving cameras is a natural next step toward 4D open-vocabulary scene understanding.
We believe the proposed semantic mesh representation offers a strong basis for pursuing both directions.

\bibliographystyle{splncs04}
\bibliography{main}

\end{document}